# People selectively humanize AI speakers during speech comprehension

Xiaohui Rao[1], Hanlin Wu[1], Max S. Dunn[3], Clara D. Martin[4,5], Benjamin R. Cowan[6], Zhenguang G. Cai[1, 2,*]

[1] Department of Linguistics and Modern Languages, The Chinese University of Hong Kong, Hong Kong SAR, China

[2] Brain and Mind Institute, The Chinese University of Hong Kong, Hong Kong SAR, China

[3] Department of English and Communication, The Hong Kong Polytechnic University, Hong Kong SAR, China

[4] Basque Center on Cognition, Brain and Language, San Sebastian-Donostia, Spain

[5] Ikerbasque Basque Foundation for Science, Bilbao, Spain

[6] School of Information and Communication Studies, University College Dublin, Belfield, Dublin 4, Ireland

**Author notes**

Correspondence should be addressed to Zhenguang G. Cai, Department of Linguistics and Modern Languages, Leung Kau Kui Building, The Chinese University of Hong Kong, Shatin, N.T., Hong Kong; zhenguangcai@cuhk.edu.hk.

# Abstract

Listeners often use vocal cues to infer a speaker’s identity (e.g., age, gender) and interpret what the speaker says in light of those inferences. As spoken interactions with AI become more common, it remains unclear whether listeners draw on similar expectations when interpreting speech from human and AI speakers and whether they form comparable neural representations of the speakers themselves. To explore this, we recorded electroencephalography from 104 native Mandarin listeners who heard adult- and child-sounding voices describe social and biological experiences congruent or incongruent with the speaker’s apparent age. Listeners knew about the source, i.e., which voices were human or AI-generated. Event-related potentials showed comparable congruency effects across sources: social incongruency elicited right frontocentral negativity, and biological incongruency elicited posterior positivity, with no source differences. However, neural patterns reflected the combination of speaker identity and message meaning more strongly for human than for AI speech. More positive societal attitudes toward AI were associated with a smaller human-AI difference. These findings suggest selective humanization: listeners apply expectations about humans to AI speech without necessarily representing speaker and message in the same way as for humans.

In human-human communication, listeners often make use of vocal cues from their interlocutor (i.e., the speaker) to infer who they are (e.g., in terms of dialect, age, gender) and interpret utterances against the inferred speaker identity. For example, when a word has different dominant meanings in different dialects of a language (e.g., “flat” or “gas” between British and American English), they tend to arrive at the meaning that is dominant in the speaker’s dialect (e.g., more often interpreting “gas” as referring to automobile fuel when it is spoken in the American than British accent)[1]. It has been proposed that people infer a mental model of their interlocutor and use it to guide utterance interpretation (a phenomenon known as interlocutor modeling)[2–5]. More importantly for the current study, people can have a mental model of their interlocutor’s age (e.g., a child versus an adult) and use it to constrain their interpretation of the interlocutor’s utterances. For example, listeners would be more surprised to hear “I like going to bars at night to drink and relax” in a child voice than in an adult voice, presumably because the bar-going message is incongruent with the mental model of a child.

Nowadays, speech large language models (Speech LLMs) allow AI agents to communicate through fluent language and expressive, human-like speech[6]. A human-like voice may lead listeners to expect human experiences and characteristics, even though the AI speaker has neither a human body nor a personal history. As AI agents take on roles ranging from tutors to companions and romantic partners[7–9], it is increasingly important to understand how human-like qualities in their speech affect the way people understand what they say.

Event-related potential (ERP) studies of human communication show that speaker-related expectations influence ongoing comprehension. Van Berkum and colleagues found that, relative to congruent ones, statements conflicting with expectations conveyed by a voice, such as a child describing drinking wine, elicited a larger N400, a negative-going ERP response around 400 ms associated with difficulties making sense of words in a context[10]. Wu and Cai further distinguished expectations based on social stereotypes from those based on biological knowledge. Relative to congruent statements, socially incongruent statements (e.g., a man saying he was going to get a manicure) elicited an N400 effect, whereas biologically incongruent statements (e.g., a man saying he had been pregnant) elicited a P600 effect, a later positive-going ERP response. Wu and Cai interpreted the N400 effect as reflecting difficulty integrating a socially unexpected statement with knowledge about the speaker, and the P600 effect as reflecting an attempt to resolve a possible error when the statement conflicted with biological knowledge[11]. These studies show that listeners draw on expectations about human speakers when interpreting their words, with different responses to violations of social and biological expectations.

The Computers Are Social Actors (CASA) framework suggests that people apply social expectations and interpersonal rules for human interactions to computers[12]. Likewise, Epley and colleagues’ theory of anthropomorphism proposes that people draw on knowledge about themselves and other humans to infer the characteristics of nonhuman agents. These inferences may be adjusted when knowledge specific to the nonhuman agent is available[13]. Such alternative knowledge may include beliefs about machines’ capabilities and limitations that shape how people interpret their behavior, as described in Sundar’s account of the machine heuristic[14]. These expectations may also develop through interaction with the machine. Gambino and colleagues propose that people can acquire specific ways of interacting with machines, rather than simply transferring those learned through interaction with humans[15]. Lee’s integrative account brings these perspectives together by proposing that unexpected messages can draw attention to their source, giving beliefs about AI a greater role in how people interpret AI-generated messages[16]. Likewise, work by Doyle and colleagues highlights that, much like in human dialogue, people do indeed form interlocutor models (termed *partner models*), which are multidimensional in nature including evaluations of agent competence and capability, their human-likeness as well as their communicative flexibility[17,18]. Similar to Epley and colleagues’ account[13], this work on partner models proposes that people use the human-like cues common in AI agent design to inform their partner models of AI partners while also using previous experiences with AI tools, assumptions and stereotypes to shape these initial models[17] (akin to *global* models in human dialogue[19]), updating these to be more specific (akin to the concept of *local* models[20]) to an AI partner based on their direct AI interaction experiences[20,21]. Together, these accounts suggest that knowledge about humans may provide a starting point for understanding an AI partner, while beliefs about machines and experience with them may shape which expectations are applied. In speech comprehension, listeners may therefore retain expectations evoked by a human-like voice while adjusting them in light of the speaker’s artificial identity.

Empirical studies show that human-like responses to AI communication can coexist with effects of artificial identity. Yin and colleagues found that AI-generated replies made recipients feel more heard than human-written replies, yet an AI label reduced this benefit[22]. Rubin and colleagues similarly found that the same AI-generated responses were judged more empathic and supportive when attributed to humans than when attributed to AI[23]. In language production, Cowan and colleagues asked participants to name pictures while interacting with either a human partner or an artificial agent with a synthetic voice. In both cases, participants used American English terms such as “elevator” more often with an American-accented partner than with an Irish-accented partner[24]. Dunn and Cai observed alignment in the use of redundant descriptions with both human and artificial agents across three experiments. In one experiment, participants used redundant descriptions significantly more often overall with artificial agents than with humans[25]. In language comprehension, Rao and colleagues observed N400 and P600 effects to semantic anomalies relative to control sentences under both human and AI attribution, with a smaller N400 effect and a larger P600 effect under AI attribution[26]. Source attribution also shaped the processing of nonliteral language. Humor ratings did not differ significantly between AI and human attribution, although neural responses did[27]. Contextually incongruent statements were interpreted as ironic under both AI and human attribution, but less often under AI attribution[28]. Chen and colleagues trained listeners to recognize human and AI-cloned voices and found shared neural signatures of speaker recognition across changes in speech content and prosody, alongside source-related differences in neural timing and responses to unexpected prosodic shifts[29].

These findings establish that artificial identity matters, but do not explain how people understand an AI speaker. A response to an AI label shows that source information affects processing, but does not establish whether expectations about human speakers are retained, adjusted or set aside. People might expect AI to have different abilities or intentions while still using its apparent human characteristics to interpret what it says. At the same time, a response shared across human and AI speech could reflect the use of a broad category, such as age, without implying similar representations of the particular speaker and their messages. The unresolved issue is therefore how far ways of understanding human speakers extend to AI, both in the expectations applied to its words and in representations of the speaker and message.

We examined this issue by distinguishing expectations about a speaker’s apparent age from neural representations involving individual speaker identity and message meaning. An adult- or child-sounding voice evokes expectations about a person’s social experiences and biological characteristics. We therefore presented self-descriptions that were congruent or incongruent with these expectations, such as an adult versus a child describing going to bars at night or losing baby teeth (Fig. 1). One possibility is that listeners more readily attribute social experiences to an AI speaker than bodily characteristics. If so, knowing that the speaker is an AI speaker could affect congruency effects in the social and biological domains differently. A congruency effect in either domain would indicate that apparent age shaped comprehension even when listeners knew the speaker was an AI speaker. But an expectation that applies to children or adults in general tells us little about how listeners represent a particular speaker and their words. Previous research has shown that patterns of neural activity distinguish individual speakers across different utterances[30]. We therefore also examined whether neural activity jointly reflects speaker identity and message meaning to the same degree for human and AI speech.

We recruited 104 native Mandarin listeners. They heard the same scripted self-descriptions in a human block and an AI block, with different adult-child voice assignments and counterbalanced block order and item lists (Fig. 1). Speaker Source (AI, human), Domain (social, e.g., going to bars at night; biological, e.g., losing baby teeth) and Congruency (congruent, incongruent) varied within participants. To compare how listeners understood the self-descriptions in the human and AI blocks, we used ERPs and representational similarity analysis (RSA). In the ERP analysis, we compared EEG amplitudes after the onset of the critical word between congruent and incongruent statements. This comparison tested whether listeners drew on age-related expectations during comprehension[31,32]. In the RSA, we measured how much the pattern of EEG activity across electrodes differed for every pair of utterances, regardless of speaker or congruency[33,34]. We then compared the pattern of EEG differences across pairs with the patterns predicted by three models. The first model distinguished pairs of utterances from the same versus different speakers. The second captured how much the utterances differed in contextual meaning, estimated using a pretrained Chinese language model[35,36]. The third, a joint speaker-semantic model, combined differences in speaker identity and contextual meaning. We compared how closely the EEG differences followed this joint pattern in human and AI conditions. Comparable ERP congruency effects and comparable neural representations of speaker identity and message meaning across speaker sources would be consistent with broader transfer to AI. Weaker responses on both measures in the AI condition would suggest limited transfer. Different patterns across the measures would suggest selective transfer, with some ways of understanding human speakers extending to AI more readily than others.

Additionally, listeners’ broader attitudes and beliefs about AI agents may be relevant to how they understand an AI speaker, given evidence linking attitudes, trust and AI literacy to people’s responses to AI[22,37,38]. We therefore explored whether personal- and societal-level attitudes toward AI agents (concerning personal interaction and broader societal impact, respectively)[39], perceptions of AI trustworthiness and sincerity[40,41], and self-reported AI literacy[42] were associated with neural model correspondence for AI speech and with differences between human and AI speech.

**Fig. 1 | Experimental design, materials and procedure**

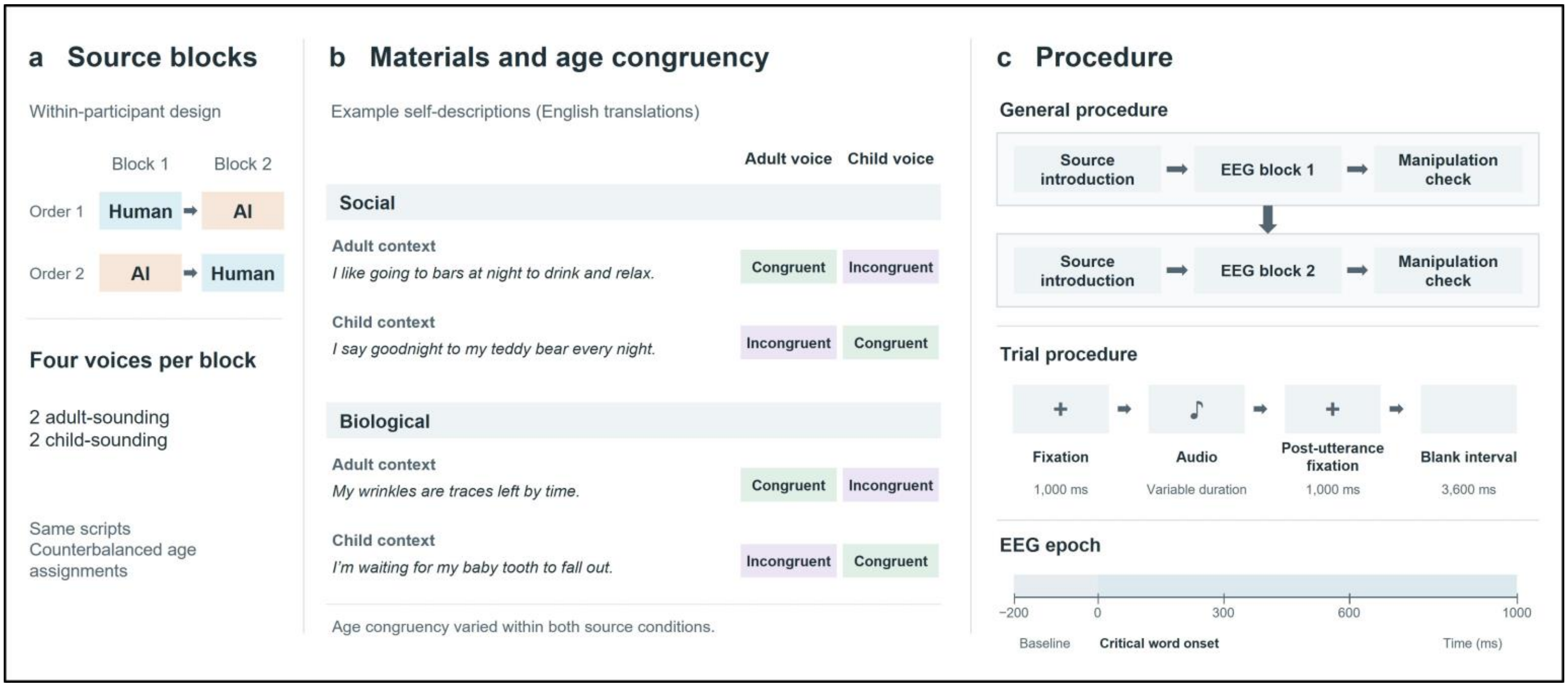

***a***, Human and AI speaker source blocks were presented in counterbalanced order within participants. Each block contained two adult-sounding and two child-sounding voices. The same scripted self-descriptions were presented under counterbalanced adult-child voice assignments. ***b***, Example materials, shown in English translation from Mandarin. Statements described social experiences or biological characteristics and were congruent or incongruent with the age conveyed by the voice. Congruency varied within both speaker source conditions. ***c***, General procedure and trial structure. Each EEG block was preceded by a speaker source introduction and followed by a manipulation check. Trials comprised fixation and an auditory sentence; a yes/no probe followed half of the filler sentences. EEG epochs were time-locked to critical-word onset, with a -200 to 0 ms baseline.

# Results

We asked whether listeners apply voice-based age expectations to the interpretation of both human and AI speech, and whether neural activity reflects the combination of speaker identity and message meaning to the same degree for the two speaker sources. Participants heard adult- and child-sounding voices produce social statements (for example, going to bars at night, saying goodnight to a teddy bear) and biological statements (for example, having wrinkles, waiting for a baby tooth to fall out) that were congruent or incongruent with the age conveyed by the voice, crossing Speaker Source (human, AI), Domain (social, biological) and Congruency (congruent, incongruent) within participants (Fig. 1).

## Anterior negativity and posterior positivity in ERP congruency effects

ERP analyses included 100 participants: 92 had usable recordings in both speaker source conditions, six in the AI speaker condition only and two in the human speaker condition only, yielding 98 recordings in the AI block and 94 in the human block. Congruency effects were defined as incongruent-minus-congruent amplitude differences. Following previous ERP studies of spoken language comprehension[11,43], we examined scalp topography and region-of-interest (ROI) amplitudes in the conventional 300-600 ms and 600-1000 ms windows. Exploratory cluster permutation analyses examined the scalp distribution of congruency effects in each domain.

### *Congruency effects in the conventional 300-600 ms window*

Topographic mixed-effects models showed no evidence that congruency effects differed across scalp regions in this window. Neither the Congruency × Posteriority interaction ($\beta = 0.12$ μV, *95% CI* [-0.35, 0.60], $p = 0.609$) nor the Congruency × Speaker Source × Posteriority interaction ($\beta = 0.42$ μV, *95% CI* [-0.05, 0.89], $p = 0.077$) was statistically significant. Neither the Congruency × Laterality interaction ($\beta = 0.18$ μV, *95% CI* [-0.05, 0.41], $p = 0.133$) nor the Congruency × Speaker Source × Laterality interaction ($\beta = -0.19$ μV, *95% CI* [-0.66, 0.27], $p = 0.416$) was statistically significant (see Supplementary Table 1, Section A1 for full results and model structures).

Because the topographic analyses detected no significant variation along either scalp axis, we next examined the 41-electrode frontal-central-parietal ROI (see Fig. 2 for ROI electrodes and waveforms). In this ROI, the overall congruency effect was not statistically significant ($\beta = 0.01$ μV, *95% CI* [-0.08, 0.09], $p = 0.901$). Neither the Congruency × Speaker Source interaction ($\beta = -0.08$ μV, *95% CI* [-0.26, 0.09], $p = 0.341$) nor the Congruency × Domain interaction ($\beta = -0.12$ μV, *95% CI* [-0.29, 0.05], $p = 0.180$) was significant. The Congruency × Speaker Source × Domain interaction ($\beta = -0.10$ μV, *95% CI* [-0.44, 0.25], $p = 0.578$) was also not significant (Supplementary Table 1, Section A2). Overall, the 41-electrode ROI showed no congruency effect or interaction between congruency and speaker source.

### *Anterior negativity and posterior positivity over 600-1000 ms*

In the 600-1000 ms window, the Congruency × Posteriority interaction was statistically significant ($\beta = 0.54$ μV, *95% CI* [0.26, 0.81], $p < 0.001$). Follow-up analyses showed that, relative to congruent statements, incongruent statements elicited more negative amplitudes at anterior sites ($\beta = -0.26$ μV, *95% CI* [-0.47, -0.05], $p = 0.014$) and more positive amplitudes at posterior sites ($\beta = 0.25$ μV, *95% CI* [0.08, 0.43], $p = 0.005$). The Congruency × Speaker Source × Posteriority interaction was not statistically significant ($\beta = 0.15$ μV, *95% CI* [-0.40, 0.69], $p = 0.600$; Supplementary Table 1, Section B1).

**Anterior negativity**. In the 23-electrode anterior ROI (Fig. 2), incongruent statements elicited more negative amplitudes than congruent statements ($\beta = -0.30$ μV, *95% CI* [-0.55, -0.05], $p = 0.021$). Neither the Congruency × Speaker Source interaction ($\beta = -0.31$ μV, *95% CI* [-0.82, 0.19], $p = 0.220$) nor the Congruency × Domain interaction ($\beta = 0.03$ μV, *95% CI* [-0.47, 0.54], $p = 0.898$) was statistically significant. The Congruency × Speaker Source × Domain interaction ($\beta = 0.35$ μV, *95% CI* [-0.65, 1.36], $p = 0.489$) was also not statistically significant (Supplementary Table 1, Section B2).

**Posterior positivity.** In the 24-electrode posterior ROI (Fig. 2), incongruent statements elicited greater positivity than congruent statements ($\beta = 0.30$ μV, *95% CI* [0.07, 0.54], $p = 0.011$). Neither the Congruency × Speaker Source interaction ($\beta = -0.05$ μV, *95% CI* [-0.54, 0.43], $p = 0.826$) nor the Congruency × Domain interaction ($\beta = -0.33$ μV, *95% CI* [-0.80, 0.14], $p = 0.165$) was significant. The Congruency × Speaker Source × Domain interaction was also not statistically significant ($\beta$ = -0.07 μV, *95% CI* [-1.00, 0.87], $p = 0.890$, Supplementary Table 1, Section B3).

Together, the topographic and ROI analyses showed that, relative to congruent statements, incongruent statements elicited more negative anterior amplitudes and more positive posterior amplitudes in the 600-1000 ms window. The absence of statistically significant interactions with speaker source in these analyses was consistent with a comparable late response pattern for AI and human speech.

# Fig. 2 | ERP congruency effects in human and AI speech

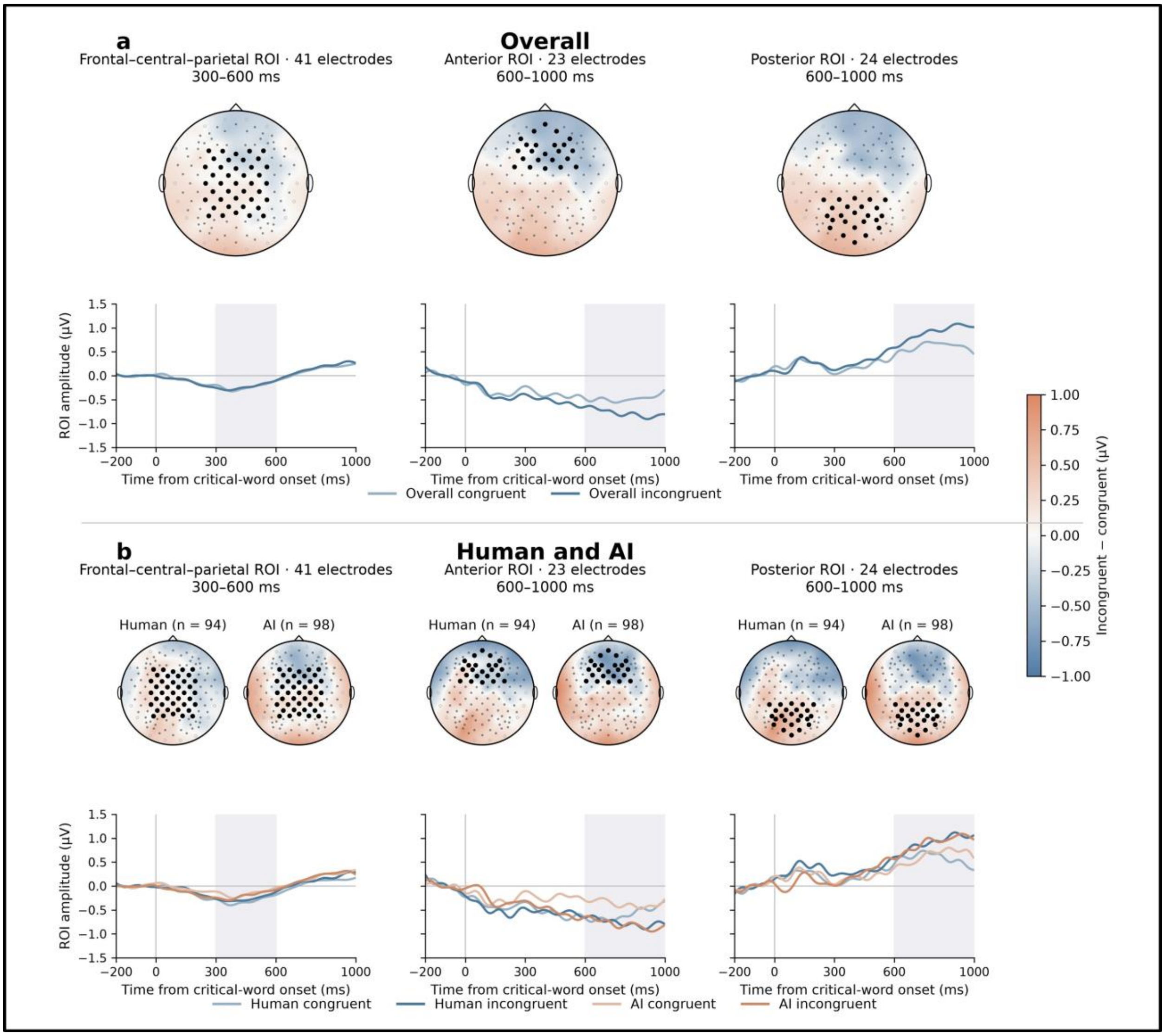

***a***, Scalp topographies and ERP waveforms averaged across human and AI speaker sources and across statement domains. ***b***, Scalp topographies and ERP waveforms shown separately for human ($n = 94$) and AI speaker sources ($n = 98$), averaged across statement domains. In both panels, scalp maps show the whole-scalp congruency effect (incongruent minus congruent amplitude) averaged over the time window indicated above each column. Warm colors indicate more positive amplitudes for incongruent statements, and cool colors indicate more negative amplitudes. Black dots mark the electrodes included in each ROI. From left to right, the ROIs are frontal-central-parietal (41 electrodes, 300-600 ms), anterior (23 electrodes, 600-1000 ms) and posterior (24 electrodes, 600-1000 ms). Waveforms show ROI-averaged amplitudes for congruent and incongruent statements. Both scalp maps and waveforms use average-referenced EEG. Grey shading marks the analysis windows. Time zero marks critical-word onset.

**Fig. 3 | Spatiotemporal clusters in the ERP congruency effects**

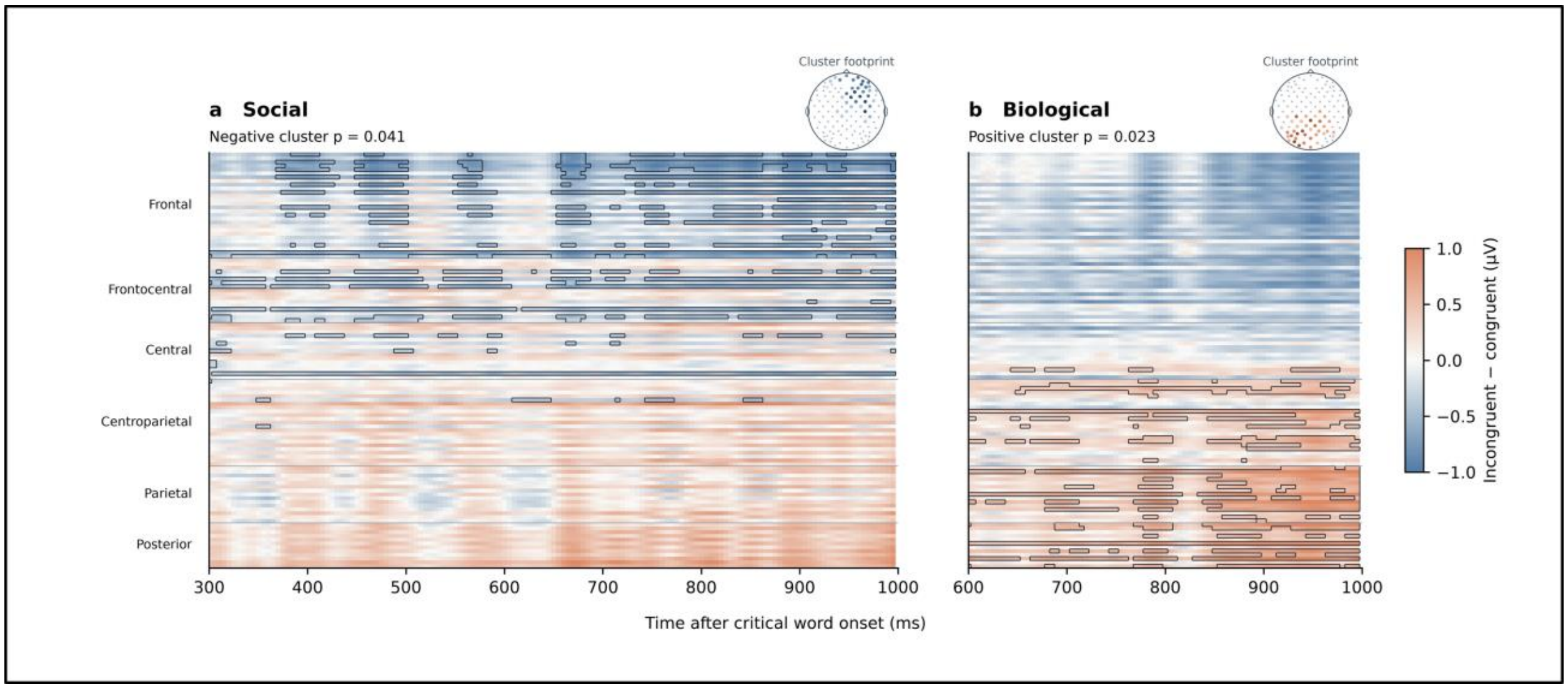

***a***, Social statements, with a one-sided negative search over 300-1000 ms. ***b***, Biological statements, with a one-sided positive search over 600-1000 ms. Heatmaps show incongruent-minus-congruent amplitudes averaged equally across AI and human voices within each of 92 participants. Rows represent 110 electrodes grouped by scalp region. Outlines mark clusters with within-domain corrected $p < 0.050$. In each inset, darker points mark electrodes that belong to the cluster for a greater proportion of the search window.

### *Theory-guided exploratory analyses by domain*

Previous research reported prolonged negative-going responses to statements incongruent with expectations based on the speaker’s voice[10]. Wu and Cai[11] reported an N400 effect for incongruent social statements in the 300-600 ms window. The negativity remained statistically significant in the 600-1000 ms window, whereas incongruent biological statements elicited a late positivity in that window. In our 100-ms scalp maps, anterior negativity for social statements became clearer from around 300 ms, and posterior positivity for biological statements was most apparent in the later bins (Supplementary Fig. 1). Guided by these patterns and prior findings, we ran separate exploratory whole-scalp cluster permutation analyses to test for negativity for incongruent social statements at 300-1000 ms and positivity for incongruent biological statements at 600-1000 ms. Incongruent social statements elicited more negative amplitudes than congruent social statements over right frontocentral sites (300-995 ms, peak at C4 at 880 ms, cluster-corrected $p = 0.041$). Incongruent biological statements elicited more positive amplitudes than congruent biological statements over posterior sites (600-995 ms, peak at POO5 at 880 ms, cluster-corrected $p = 0.023$). Both results use within-domain correction (Fig. 3). Direct two-sided comparisons yielded no significant clusters for social (cluster-corrected $p = 0.954$) or biological statements (cluster-corrected $p = 0.267$).

### *Summary of ERP findings*

Topographic and ROI analyses showed that incongruent statements elicited more negative amplitudes at anterior sites and more positive amplitudes at posterior sites than congruent statements in the 600-1000 ms window (Fig. 2). Exploratory analyses identified a right frontocentral negative cluster for the congruency effect in social statements and a posterior positive cluster for the congruency effect in biological statements (Fig. 3). The late-window ROI analyses detected no statistically significant Congruency × Speaker Source interactions, and direct comparisons yielded no statistically significant clusters in either domain. Together, these findings were consistent with comparable ERP congruency effects for AI and human speech.

## **Neural activity reflected the combination of speaker identity and message meaning more strongly in the human condition**

To test whether multichannel neural patterns reflected speaker identity, contextual meaning or their combination, we computed time-resolved Spearman correlations between neural dissimilarities and each model’s dissimilarities in the 92 participants with usable recordings in both speaker source conditions. The joint speaker-semantic model assessed whether neural differences between utterances reflected speaker identity and message meaning in combination (see Methods for model construction). Participant-level correlations were Fisher-transformed and tested using sign-flip cluster tests (5000 sign flips): one-sided tests for positive correspondence with the speaker and contextual-semantic models, and two-sided tests for correspondence with the joint model and for all paired human-AI speaker comparisons. The family-wise error rate (FWER) was controlled across 0-1000 ms within each model and contrast.

To test whether neural activity reflected the combination of speaker identity and message meaning to the same degree in the human and AI speaker conditions, we compared participant-level joint-model correlations in a two-sided paired cluster test. Neural activity corresponded more strongly to the joint speaker-semantic model in the human than in the AI speaker condition (AI minus human, 450-790 ms, cluster mass = 40.82, cluster-corrected $p = 0.034$; Fig. 4 and Supplementary Table 2). In the human condition, neural representations showed statistically significant correspondence with the speaker model (90-450 ms, cluster mass = 48.41, one-sided cluster-corrected $p = 0.016$) and the joint model (270-970 ms, cluster mass = 91.21, two-sided cluster-corrected $p = 0.006$). No statistically significant correspondence with the contextual-semantic model alone was detected in either condition, or with the speaker or joint model in the AI speaker condition.

**Fig. 4 | Neural representations of speaker identity and message meaning in the human and AI conditions**

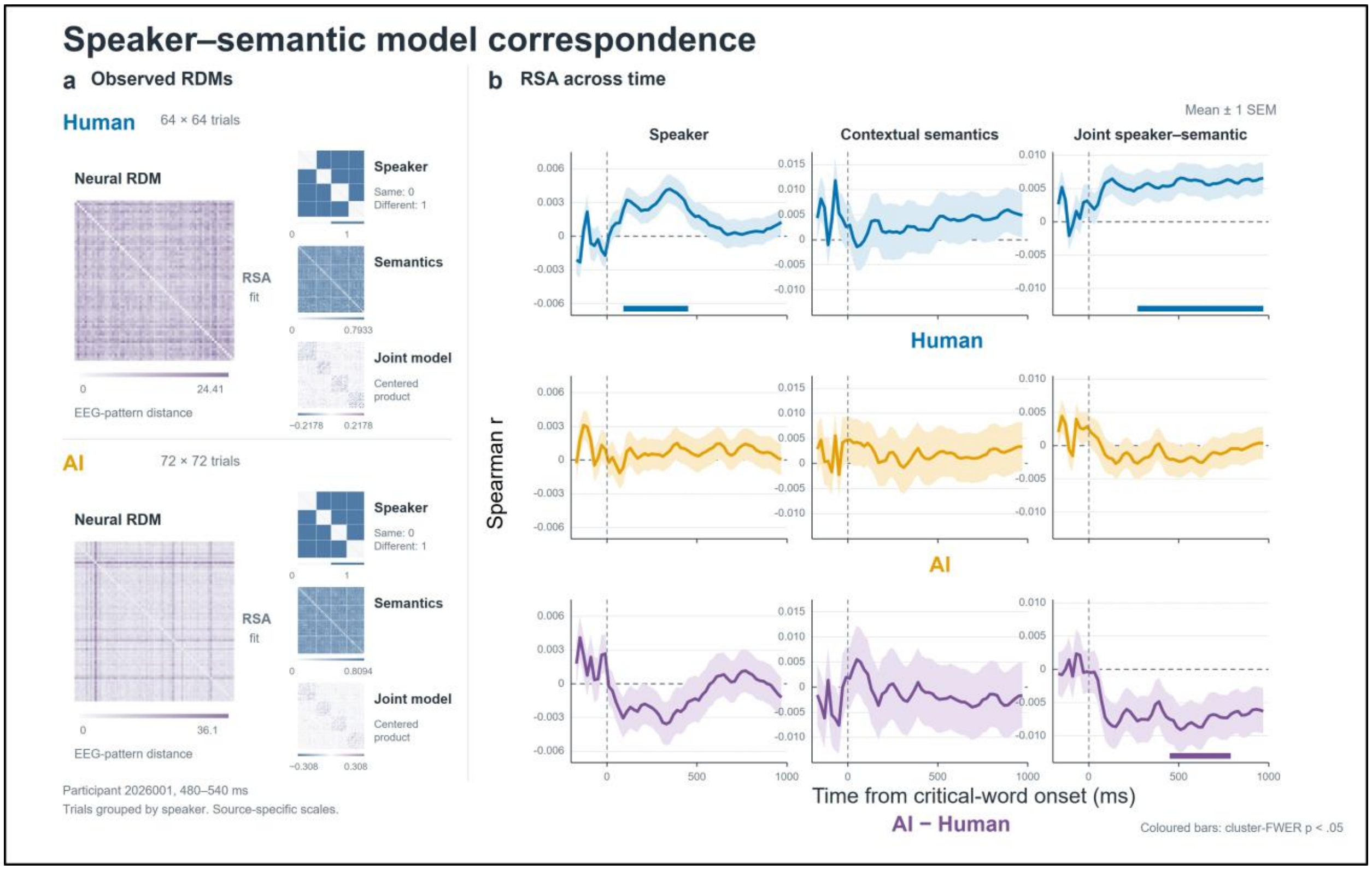

***a***, Observed neural and model representational dissimilarity matrices (RDMs). Model RDMs describe speaker identity, contextual semantics and their combination. The joint model is the elementwise product of the mean-centered speaker and contextual-semantic RDMs. ***b***, Group-level RSA across time for 92 paired participants. Columns show the speaker, contextual-semantic and joint models; rows show human voices, AI voices and paired AI - Human differences. Human and AI lines show mean Spearman $r$, while the AI - Human row shows the mean paired difference in Fisher $z$-transformed correlations ($z_{\mathrm{AI}} - z_{\mathrm{Human}}$); shading indicates ±1 *SE* across participants. Colored horizontal bars mark clusters surviving temporal cluster-FWER correction within each model and contrast ($p < 0.050$): human speaker correspondence (90-450 ms, $p = 0.016$), human joint correspondence (270-970 ms, $p = 0.006$) and the direct paired joint-model contrast (450-790 ms, $p = 0.034$). In the AI - Human row, negative values indicate stronger correspondence between neural and model RDMs in the human than in the AI condition. Inference used participant-level Fisher-transformed correlations and 5000 sign flips. Speaker and semantic correspondence tests were one-sided for positive effects; joint correspondence and paired comparisons were two-sided. Separate component-adjusted and acoustic-adjusted analyses are reported in the text and Supplementary Table 2.

To test whether the speaker source difference remained after controlling for speaker identity and semantics, we computed partial Spearman correlations between neural and joint-model dissimilarities, in the same 92 participants, with speaker identity and semantics included as control variables. Neural representations showed statistically significant positive correspondence with the joint speaker-semantic model in the human speaker condition (70-650 ms, cluster mass = 75.67, $p = 0.012$; 690-970 ms, cluster mass = 33.84, $p = 0.047$) but not in the AI speaker condition. Correspondence with this model was statistically significantly stronger in the human than in the AI condition at 70-350 ms (cluster mass = 38.67, $p = 0.042$) and 410-670 ms (cluster mass = 36.29, $p = 0.045$; Supplementary Table 2).

To test whether acoustic differences between the human and AI speech recordings accounted for the speaker source difference, we computed partial Spearman correlations between neural and joint-model dissimilarities, controlling for critical-word mean $F0$, $F0$ standard deviation, spectral shape and time-aligned $F0$-contour distances in the same 92 participants. Correspondence with the joint speaker-semantic model remained statistically significantly stronger in the human than in the AI speaker condition (450-670 ms, cluster mass = 28.44, cluster-corrected $p = 0.049$). In the human speaker condition, correspondence with the joint model remained statistically significantly positive (70-970 ms, cluster mass = 116.09, $p = 0.003$), whereas no statistically significant correspondence was detected in the AI speaker condition (Supplementary Table 2). The analyses controlling for speaker identity and semantics and those controlling for acoustic differences were conducted separately.

## Societal attitudes were associated with joint-model correspondence

We used Bayesian regression to explore whether attitudes toward AI agents were associated with RSA measures in 92 participants with data from both speaker sources. Each model jointly included six predictors: personal-level positive attitudes, personal-level negative attitudes, societal-level positive attitudes, societal-level negative attitudes, the AI trust/sincerity composite and self-reported AI literacy[39–42]. Internal consistency estimates (Cronbach’s $\alpha$) for these measures are reported in the Questionnaires subsection of the Methods. The RSA time windows were defined by the group-level RSA clusters.

More positive societal attitudes were associated with stronger correspondence with the joint model for AI speech over 270-970 ms (standardized $\beta = 0.256$, 95% credible interval [0.029, 0.487]). They were also associated with a smaller human-minus-AI difference in joint-model correspondence over 450-790 ms ($\beta = -0.304$, 95% credible interval [-0.531, -0.077]). The other coefficients had 95% credible intervals that included zero (Fig. 5 and Supplementary Table 3).

Participants also evaluated the AI partners using the Partner Modeling Questionnaire (PMQ) after the AI speaker block[18]. Across all 104 participants, the mean total score was 4.11 ($SD = 0.52$). Mean subscale scores were 4.19 ($SD = 1.00$) for communicative competence and dependability, 3.85 ($SD = 1.13$) for human-likeness in communication and 4.37 ($SD = 1.16$) for communicative flexibility (see Methods for internal consistency).

**Fig. 5 | Associations between questionnaire scores and RSA measures**

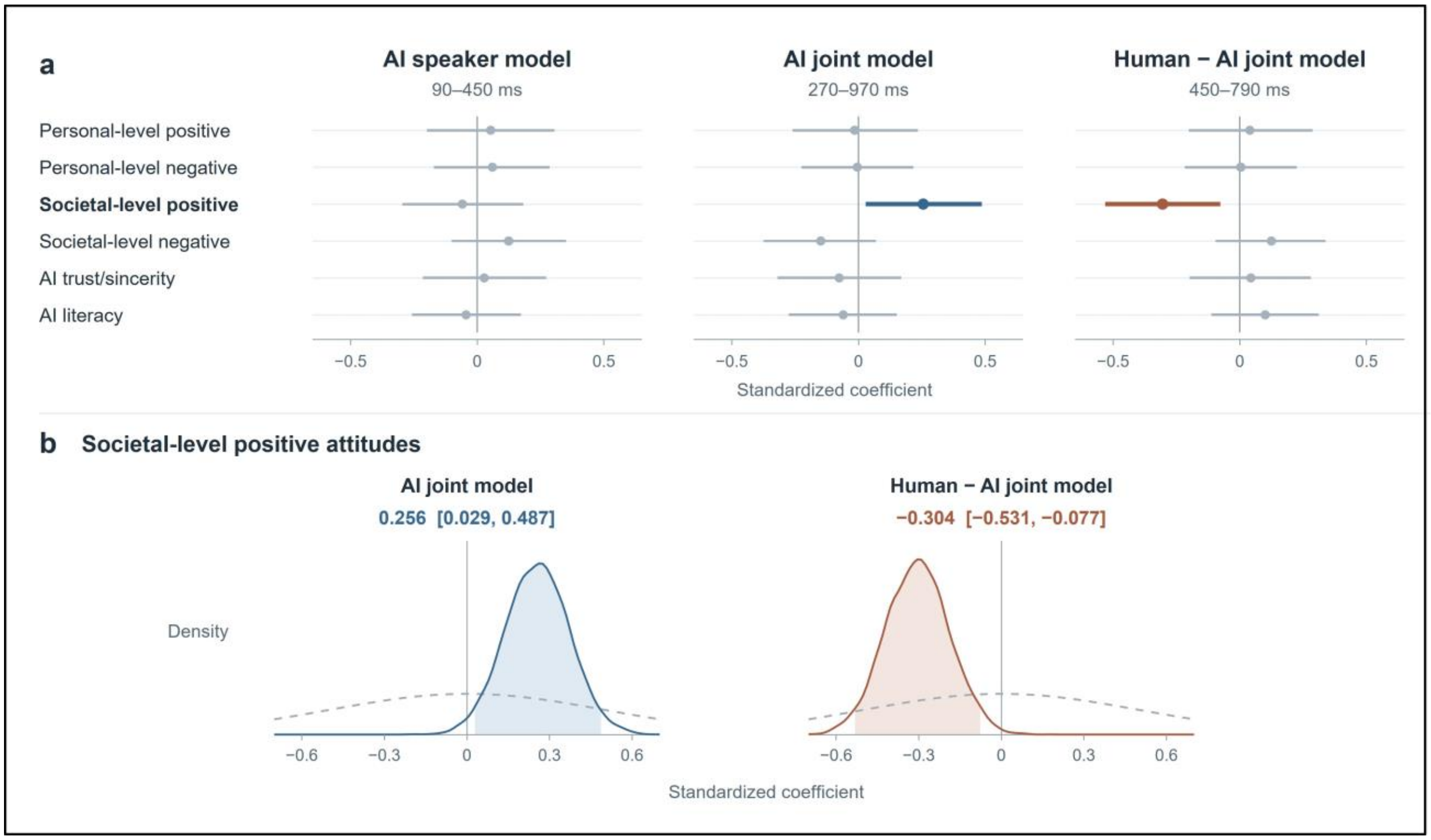

***a***, Standardized coefficients for the three RSA outcomes. All six predictors were entered jointly ($n = 92$). Points show posterior means and bars show 95% credible intervals. Colored intervals exclude zero. ***b***, Posterior distributions for the associations of societal-level positive attitudes with AI joint-model correspondence and the human-minus-AI difference in joint-model correspondence. Shading marks 95% credible intervals. Dashed curves show the Normal(0, 0.50) prior.

## Discussion

Listening to a Speech LLM does not simply turn human interlocutor models on or off. Instead, we show that humanization during speech comprehension is selective. Across social and biological domains, age-incongruent statements elicited comparable neural responses for human and AI speech—an anterior negativity and posterior positivity in late-window ROI analyses. Theory-guided exploratory analyses likewise identified a right frontocentral negative cluster for social statements and a posterior positive cluster for biological statements, with no significant differences between human and AI speech. By contrast, neural activity reflected the combination of speaker identity and message meaning more strongly for human than for AI speech. Moreover, this human-AI difference was smaller among listeners with more positive societal-level attitudes toward AI.

The distinction between social and biological expectations clarifies which expectations about humans listeners applied to AI speech. Van Berkum and colleagues showed that words conflicting with voice-based expectations elicited an N400 effect[10]. Wu and Cai further found that incongruent social statements elicited a centro-posterior N400 effect at 300-600 ms, extending into the 600-1000 ms window, whereas incongruent biological statements elicited a P600 effect in the later window[11]. They proposed that listeners resolve socially unexpected statements by integrating them with speaker knowledge, whereas biological conflicts prompt listeners to treat the incongruency as a possible error and reconsider their interpretation. In our theory-guided exploratory analyses, the right frontocentral congruency effect in the social domain was comparable across human and AI speech, spanning the N400 and later windows with a more frontal distribution than in Wu and Cai[11]. Because Van Berkum and colleagues tentatively linked late anterior negativity to additional inferencing about speaker-incongruent utterances[10], this sustained negativity may reflect listeners’ efforts to make sense of an unexpected yet plausible experience for someone of the speaker’s apparent age. Likewise, the late posterior congruency effect in the biological domain was comparable across human and AI speaker sources, likely reflecting reconsideration of a bodily experience that seems implausible for a speaker of that apparent age. Together, these responses suggest that listeners used the age conveyed by the voice to judge whether social experiences and biological characteristics fit both human and AI speakers.

Notably, whereas previous studies found that AI attribution attenuates or alters neural responses to anomalies[26], humor[27] and irony[28], aspects of language tied to a speaker’s communicative intentions and world-knowledge competence, age-related expectations here remained unattenuated. One possibility is that expectation adjustment is selective across cue types: listeners may recalibrate expectations about what an AI intends or knows, whereas rich human-like vocal cues (such as apparent age) cross a perceptual threshold that automatically activates category-based expectations about human speakers, even when those experiences are impossible for an AI agent. A schema account helps explain why such age-related expectations can carry over to AI speech even when listeners represent individual speakers and their messages differently. A schema organizes knowledge about what is typical of a category while leaving room for variation among its members[44,45]. A child-sounding voice may therefore make “I lost a baby tooth” sound age-appropriate, even when listeners know that the speaker is artificial and has no teeth. Judging whether a statement fits an age category leaves open how listeners link that statement to the particular speaker. Formisano and colleagues showed that neural activity distinguishes individual speaker identity across utterances[30]. Here, neural activity reflected the combination of speaker identity and message meaning more strongly in the human than in the AI condition. This difference remained in separate analyses controlling for speaker identity and semantics, and for measured acoustic features.

Together, these findings refine theoretical accounts of human-AI communication and language comprehension in two ways. First, they bridge classic CASA (which proposes that people apply social roles, expectations and rules from human-human to human-computer interaction) and its machine-specific extension (which proposes that people also develop distinct human-machine scripts)[12,15] by mapping selective humanization onto partner-model frameworks[17–20]. Rather than asking whether listeners apply a human-human or human-machine script to inform their interlocutor models, our results show that human-like vocal cues rapidly engage global, category-based expectations, whereas deeper, speaker-specific integration remains attenuated. Second, our findings advance accounts of interlocutor modeling during speech comprehension[2–5] by showing that voice-driven schema activation and the integration of speaker identity with message meaning are functionally separable.

These age-related neural responses occurred even though participants did not, on average, strongly rate the AI partners’ communication as human-like: the mean PMQ human-likeness score was close to the scale midpoint ($M = 3.85$ on a 1-7 scale). Thus, vocal cues can keep human knowledge accessible during comprehension even when overall human-likeness ratings remain moderate[13]. Just as Kleinberg and colleagues showed that perceived empathy and perceived humanness can diverge in evaluations of LLM-generated advice[46], an overall judgment of human-likeness can miss the specific assumptions listeners apply during comprehension, consistent with evidence that perceived humanness in speech interfaces comprises multiple distinct dimensions (such as vocal qualities, partner identity and interpersonal connection) rather than a single global trait[47].

How these expectations and representations extend to AI speakers may also depend on the listener. Yin and colleagues found that the negative effect of an AI label on feeling heard was smaller among recipients with more positive attitudes toward AI[22]. In the present study, higher societal-level positive attitudes, reflecting more favorable views of the societal benefits of artificial agents, were associated with stronger neural correspondence with the combination of speaker identity and message meaning for AI speakers, and a smaller human-minus-AI difference in that correspondence. Listeners who view AI’s societal role favorably may be more willing to represent AI speakers as distinct individuals during comprehension, highlighting public attitudes, beyond vocal design, as a key factor in how people engage with AI.

More broadly, these findings have practical implications for Speech LLMs deployed as tutors, assistants and companions, where designers often endow agents with human-like vocal cues, conveying age, gender or emotional warmth, to foster rapport[7–9]. Specifically, they highlight two considerations for such applications. First, transparency disclosures alone (telling users that a speaker is AI) do not prevent human-like vocal cues from triggering automatic human expectations about the speaker’s experiences and bodily capacities. Second, evoking these human-like schema responses does not mean that users represent or treat the AI as a distinct conversational partner; deeper integration of speaker identity and message meaning remains weaker than for humans.

These findings point to three directions for future work. First, moving beyond passive listening to single utterances, interactive and longitudinal studies could test whether repeated experience with a specific AI speaker strengthens neural speaker-meaning integration over time, as partner-modeling accounts predict[18,20,21,48]. Second, systematically varying other vocal cues (e.g., gender, emotional prosody or accent) alongside AI disclosures could clarify which human expectations transfer automatically and which are recalibrated. Third, in applied settings, field studies are needed to examine how aligning an agent’s vocal persona with its actual capabilities shapes user trust, calibrated reliance and comprehension during extended real-world use.

Our findings show that humanizing a Speech LLM is neither all-or-nothing nor governed solely by knowing that it is artificial. Faced with human-like AI voices, listeners neither fully treat the speaker as human nor fully discount it: vocal cues automatically recruit human social and biological schemas, while speaker-meaning representations remain attenuated and sensitive to listeners’ attitudes. Understanding how people converse with AI therefore requires mapping which facets of human comprehension are recruited and which are held back.

# Methods

## Participants, ethics and analysis samples

The sample comprised 104 neurologically healthy, right-handed native Mandarin speakers with normal hearing (52 females and 52 males; age 18-35 years, $M = 24.19$, $SD = 3.73$). Participants gave informed consent and received HKD 200. The Joint Chinese University of Hong Kong-New Territories East Cluster Clinical Research Ethics Committee approved the study. Following previous procedures[11], we excluded 16 of 208 EEG recordings (104 per speaker source) because artifacts affected more than 40% of their critical trials. ERP analyses included the remaining 192 recordings (98 AI, 94 human) from 100 participants (51 females, 49 males). Ninety-two participants (47 females, 45 males) had usable recordings from both speaker sources and complete questionnaire data for the paired RSA and Bayesian analyses.

## Design, materials and counterbalancing

We used a $2 \times 2 \times 2$ within-participant design crossing Speaker Source (Human, AI), Domain (Social, Biological) and speaker-message Congruency (Congruent, Incongruent). Domain varied between critical sentences, whereas Speaker Source and Congruency varied within sentences across counterbalanced assignments.

Following Wu and Cai[11], we constructed 80 Mandarin self-descriptions: 40 social statements describing age-associated experiences, activities or roles, and 40 biological statements describing age-associated bodily characteristics or developmental processes. Each domain contained 20 statements appropriate for adults and 20 for children (Fig. 1b). Each statement was available as a prerecorded audio stimulus in an adult-sounding and a child-sounding version for both the human and AI conditions. A statement was congruent when it matched the age conveyed by the voice and incongruent otherwise.

Participants completed one Human block and one AI block. Each block contained all 80 critical sentences and 80 age-neutral fillers, with 20 critical trials in each Domain × Congruency cell. Each speaker source condition included four male voice identities: a younger child, an older child, a younger adult and an older adult. Each voice contributed 20 critical trials per block (Fig. 1a).

Participants heard the same critical sentences in both speaker source blocks, with complementary item lists reversing each sentence’s adult-child voice assignment and thus its congruency. Item-list assignment and speaker-block order were counterbalanced across participants.

## Material norming and voice pretests

### *Material characteristics and norming*

Each critical sentence contained a two- or three-character critical word at which the age-relevant content became available. At least three characters preceded and followed each critical word, giving listeners time to hear the speaker’s voice and keeping the word away from the sentence ending. Social and biological items did not differ significantly in critical-word frequency (SUBTLEX-CH[49]; $t(78) = -1.14$, $p = 0.259$) or character length (social: $M = 2.20$ characters; biological: $M = 2.18$ characters; $t(78) = -0.28$, $p = 0.778$). Self-descriptions assigned to the same speaker did not contradict one another.

Thirty raters who did not participate in the main EEG experiment evaluated the written sentence materials on a 1-7 age-likelihood scale (1, definitely a young boy; 4, equally possible; 7, definitely an adult man). Ratings were averaged across raters for each sentence. Because the adult- and child-congruent conditions contained different items, item-level Welch independent-samples $t$-tests were used. Social adult-congruent items ($M = 6.50$, $SD = 0.46$) were rated as more adult-like than social child-congruent items ($M = 1.71$, $SD = 0.38$; $t(36.70) = 35.61$, $p < 0.001$, 95% $CI$ [4.52, 5.07]). Biological adult-congruent items ($M = 6.51$, $SD = 0.58$) were likewise rated as more adult-like than biological child-congruent items ($M = 1.56$, $SD = 0.46$; $t(36.24) = 29.89$, $p < 0.001$, 95% $CI$ [4.61, 5.28]). Ratings for child-congruent items were reverse-scored (8 - original rating), so that higher scores consistently indicated a closer match to the intended age group. These scores did not differ significantly between social and biological items ($t(75.67) = -0.70$, $p = 0.489$). For the 80 fillers, a one-sample $t$-test showed that the mean item rating did not differ significantly from the neutral scale midpoint of 4 ($M = 4.00$, $SD = 0.20$; $t(79) = -0.09$, $p = 0.927$).

### *Voice characteristics and pretests*

To minimize acoustic differences between the human and AI recordings, we used MiniMax Audio’s speech-2.5-hd text-to-speech model to generate the AI recordings using four male voices cloned from human reference recordings, with background-noise removal and accent optimization. Text-to-speech synthesis is one way that Speech LLMs deliver spoken responses. The AI and human recordings used the same scripts. All human and AI recordings underwent peak amplification to 0 dB, noise reduction and perceptual loudness normalization to -16 LUFS.

Post hoc acoustic comparisons assessed critical-word mean fundamental frequency ($F0$) and $F0$ variability (the standard deviation across voiced frames) in 160 sentence-speaker versions per speaker source. Praat via Parselmouth extracted $F0$ every 10 ms over a 60-600 Hz range, using annotated critical-word onsets and durations. Differences between corresponding AI and human versions were analyzed with speaker fixed effects, weighting the four speakers equally in the overall contrast. Mean $F0$ was 209.23 Hz for AI and 210.62 Hz for human speech ($t(156) = -0.52$, $p = 0.605$); $F0$ variability was 41.30 and 39.39 Hz ($t(156) = 0.60$, $p = 0.549$).

Three rating tasks assessed perceived age, naturalness and speaker source. Each task included 30 retained raters who had not participated in the EEG experiment or written-material norming. Age estimates were obtained for eight voices (two adult-sounding and two child-sounding voices in each speaker source condition). The naturalness and perceived-speaker-source tasks each included 160 recordings, comprising 80 AI and 80 human recordings. Naturalness was rated from 1 (completely unnatural) to 7 (completely natural). Perceived speaker source was rated from 1 (definitely AI-generated) to 7 (definitely spoken by a human), with 4 indicating that either speaker source was possible. Ratings were averaged within rater and condition and compared using two-sided paired $t$-tests. All standard deviations below were calculated across rater means. Adult voices were rated as older than child voices (adult: $M = 28.56$ years, $SD = 4.28$; child: $M = 11.61$ years, $SD = 3.29$; difference = 16.95 years, 95% $CI$ [14.73, 19.17], $t(29) = 15.63$, $p < 0.001$). Overall perceived age did not differ significantly between AI and human voices (AI: $M = 19.55$ years; human: $M = 20.62$ years; AI-minus-human difference = -1.07 years, 95% $CI$ [-2.24, 0.11], $t(29) = -1.86$, $p = 0.073$). Naturalness ratings did not differ significantly between AI ($M = 4.97$, $SD = 0.96$) and human speech ($M = 5.03$, $SD = 0.96$; AI-minus-human

difference = -0.06, *95% CI* [-0.14, 0.02], $t(29) = -1.52$, $p = 0.139$). Perceived-speaker-source ratings were higher for human ($M = 4.43$, $SD = 0.53$) than AI recordings ($M = 4.02$, $SD = 0.56$; AI-minus-human difference = -0.42, 95% *CI* [-0.62, -0.22], $t(29) = -4.25$, $p < 0.001$; Supplementary Fig. 2).

The voice pretests confirmed that adult and child voices conveyed different ages. AI and human recordings did not differ significantly in overall perceived age or naturalness, while human recordings received higher perceived-human-source ratings.

## Experimental procedure

Before each block, participants were told whether they would hear human speakers or Speech LLM-powered AI partners. Each of the four named speakers was introduced with a short age-neutral recording similar to a filler sentence (for example, following the format of ‘This is [name]’). Adult or child status was inferred from the voice and was not stated. Each trial comprised a 1000 ms fixation, sentence playback, a 1000 ms post-utterance fixation and a 3600 ms blank interval. A yes/no probe was presented on half of the filler trials; critical trials required no congruency judgment. EEG responses were time-locked to critical-word onset. After each block, participants identified their interaction partner in writing. Written responses supplemented by clarification where needed confirmed that all participants were aware of the assigned partner identity in each block.

## Questionnaires

The General Attitudes toward Robots Scale (GAToRS) assessed personal- and societal-level attitudes toward artificial agents[39]. The questionnaire instructions defined “robots” to include chatbots, physical robots and digital voice assistants, while retaining the term in the items. We used all four subscales: personal-level positive attitudes, personal-level negative attitudes, societal-level positive attitudes and societal-level negative attitudes. Each comprised five items rated on a 1-7 scale, with scores averaged within each subscale. These dimensions concern comfort and positive expectations in personal interaction, unease about personal interaction, anticipated societal benefits and concerns about societal consequences, respectively. Across all 104 participants, internal consistency was $\alpha = 0.65$, 0.78, 0.74 and 0.60 for the four respective subscales.

General perceptions of AI trustworthiness and sincerity were assessed using six bipolar adjective pairs adapted from previous research[40,41]. Three pairs measured perceived trustworthiness (dishonest-honest, untrustworthy-trustworthy and unreliable-reliable), and three measured perceived sincerity (insincere-sincere, artificial-genuine and performed-heartfelt). Each item was rated on a 7-point scale. In the regression sample, the trustworthiness and sincerity scores were moderately correlated ($r = 0.47$). Given this association, we averaged all six items to form a single AI trust/sincerity predictor for the regression analyses. The composite showed acceptable internal consistency ($\alpha = 0.80$).

The Meta AI Literacy Scale (MAILS) assessed self-reported AI literacy and related competencies[42]. The regression analyses used the 18-item AI Literacy scale, covering AI use and application, understanding, identification and ethics. Items were rated on a 0-10 scale and averaged, with higher scores indicating greater self-reported AI literacy. Across all 104 participants, internal consistency was $\alpha = 0.91$.

Specific-AI PMQ ratings were collected after the AI block and indexed evaluations of the partners experienced during the task[18]. The 18-item questionnaire assessed communicative competence and dependability, human-likeness in communication and communicative flexibility[18]. Total and subscale scores were calculated as item means on a 1-7 scale, with higher scores indicating more favorable perceptions on the corresponding dimensions. Across all 104 participants, internal consistency was $\alpha = 0.63$ for the total score and 0.89, 0.87 and 0.71 for the three respective subscales. We summarized PMQ ratings descriptively because they assessed perceptions of the specific AI partners encountered in the experiment.

## EEG processing

EEG was recorded with a 128-channel g.HIamp amplifier and active Ag/AgCl electrodes arranged according to an extended 10-20 system, referenced online to the left earlobe and sampled at 512 Hz. Impedances were kept below 30 kΩ. We preprocessed EEG in MNE-Python[50]. Before inspecting the EEG data, we specified channel exclusions to reduce contamination from peripheral artifacts[51,52]. We excluded 16 electrodes at the margins of the montage (AFp9h, NFp1h, NFp2h, AFp10h, F9, F10, T7, T8, TP7, TP8, P7, P8, POO9h, POO10h, OI1h, OI2h), together with the earlobe electrodes A1/A2, leaving 110 scalp channels.

The same preprocessed data were used for ERP and RSA analyses. We identified noisy channels in the continuous EEG before band-pass filtering using PyPREP’s NoisyChannels function (with RANSAC enabled)[53]. We band-pass filtered the analysis data at 0.1-30 Hz and computed the average reference without the flagged channels. We fitted extended Infomax ICA to a separate 1-100 Hz copy of the continuous EEG, setting the number of components to the estimated rank of the average-referenced good-channel data[50,54]. Components assigned an ICLabel probability $\geq 0.80$ for any of five artifact classes (i.e., muscle, eye, heart, line noise or channel noise) were removed from the 0.1-30 Hz data[55]. We interpolated the flagged channels using spherical splines [56] before re-referencing to the average of all 110 scalp channels.

ICA-cleaned data were epoched from -200 to 1000 ms relative to critical-word onset, baseline-corrected using the -200 to 0 ms interval and resampled to 200 Hz. AutoReject[57] with 10-fold cross-validation identified recurrently noisy channels. Channels marked locally bad in at least 60% of epochs were ranked by the proportion of affected epochs; up to five channels per recording were selected for interpolation. Final epochs were regenerated from the ICA-cleaned continuous recordings, baseline-corrected and resampled as above, and the selected channels were interpolated. Epochs were rejected if any sample across the analyzed channels and epoch interval exceeded +100 μV or fell below -100 μV. Recordings with at least 48 retained critical trials were included.

## ERP analyses

In each time window, we first used topographic models to assess the scalp distribution of congruency effects, then examined these effects at individual electrodes within ROIs. Initial analyses examined the literature-informed 300-600 ms and 600-1000 ms windows[11]. In the 300-600 ms window, the topographic models did not detect clear differences in congruency effects along either scalp axis. We examined this window using a broad 41-electrode frontal-central-parietal ROI based on previous studies of language processing under AI and human attribution[26,28]. In the 600-1000 ms window, the topographic analysis showed a positive congruency effect over posterior sites and a negative effect over anterior sites. To examine the posterior positivity, we used a 24-electrode posterior ROI informed by previous research on late responses to speaker-message incongruency[11]. We also examined a 23-electrode anterior ROI to characterize the late negativity. Figure 2 shows the electrode selections.

ERP amplitudes were analyzed using linear mixed-effects models in R with lme4 and lmerTest. Topographic models used one amplitude per trial and scalp region and tested whether the effects of Congruency, Speaker Source and Domain varied along the left-right or anterior-posterior axis. The ROI models for the 300-600 ms and 600-1000 ms windows used one amplitude per electrode per trial and included Congruency, Speaker Source, Domain and their interactions. Follow-up models examined congruency effects and differences between speaker sources within the relevant subsets of trials. Congruency was coded -0.5 (Congruent) and +0.5 (Incongruent), Speaker Source -0.5 (Human) and +0.5 (AI), and Domain -0.5 (Biological) and +0.5 (Social). Topographic models included random intercepts for participants and items, along with candidate by-participant and by-item random slopes; ROI models additionally included random intercepts and candidate random slopes for electrodes, plus a random intercept for each trial. For all topographic and ROI models, we selected random-effects structures by forward model comparison, starting from the intercept-only model and testing candidate random slopes via likelihood-ratio tests with a retention threshold of $\alpha = 0.20$[58]. The final random-effects structures are reported in Supplementary Table 1.

The exploratory whole-scalp analysis used separate time windows and search directions for the two domains, guided by previous findings on speaker-message incongruency[10]. We tested negative congruency effects for social statements over 300-1000 ms and positive effects for biological statements over 600-1000 ms. The analyses used 5 ms samples across 110 electrodes in 92 participants with paired recordings. For each domain, we ran a one-sided test of the participant-level congruency effect averaged across speaker sources and a two-sided test of the paired human-minus-AI difference in the same window. Clusters joined neighboring electrodes and adjacent time points at a pointwise threshold of $p < 0.050$. For two-sided tests, positive and negative clusters were formed separately. Electrode neighbors were defined by Delaunay triangulation. For each of 10,000 permutations, we flipped the sign of each participant’s entire contrast and recorded the maximum cluster mass, defined as the sum of absolute t values within a cluster. Corrected $p$ values used the plus-one correction.

## RSA analyses

### *Neural dissimilarity matrices*

RSA was conducted separately for each participant and speaker source block, requiring at least 48 clean epochs and four trials per domain-by-congruency cell. Each sentence was presented once per speaker source block, so we constructed neural dissimilarity matrices from single-trial EEG patterns[34]. To give the four conditions equal representation, we sampled without replacement from each condition using the number of clean trials in the smallest condition. We repeated this procedure 20 times and averaged the resulting RSA correlations.

For each sentence trial, we averaged EEG voltage separately at each electrode in 60-ms windows advanced in 20-ms steps relative to critical-word onset. We whitened the resulting voltage patterns using a shrinkage estimate of noise covariance from each recording’s baseline EEG[59]. In each time window, we constructed a neural dissimilarity matrix by computing the squared Euclidean distance between the whitened patterns of every pair of sampled trials and dividing each distance by the number of electrodes.

### *Speaker and contextual-semantic models*

Speaker distance $S_{ij}$ was 0 if utterances $i$ and $j$ came from the same speaker and 1 otherwise. Contextual-semantic distance $D_{ij}$ was the cosine distance between critical-word embeddings from a pretrained Chinese RoBERTa model (hfl/chinese-roberta-wwm-ext)[36]. We fed the text from the start of each sentence through the critical word into the model, excluding all subsequent text. To obtain the critical-word embedding, we averaged the final-layer vectors[60] for the tokens overlapping that word.

In each resampling repeat, we built the joint model by multiplying the mean-centered speaker and contextual-semantic distances before ranking: $I_{ij} = (S_{ij} - \bar{S})(D_{ij} - \bar{D})$. The means $\bar{S}$ and $\bar{D}$ were calculated across distinct utterance pairs in that repeat.

### *RSA coefficients and cluster inference*

For the primary RSA, we used Spearman correlations to test whether utterance pairs that were more dissimilar according to each model also elicited more dissimilar EEG patterns. Each pair was counted once, and no covariates were included. The human and AI curves show mean Spearman $r$ across participants. Statistical tests used Fisher-transformed correlations, and the speaker source comparison used the within-participant difference $z_{\mathrm{AI}} - z_{\mathrm{Human}}$.

To account for testing multiple time points, we grouped adjacent time points with $p < 0.050$ into clusters. We analyzed the 0-1,000 ms interval in 92 participants with data from both speaker sources. Tests for the speaker and contextual-semantic models were one-sided, testing for positive correlations. Tests for the joint model and for differences between AI and human speech were two-sided. We scored each cluster by summing its positive $t$ values for one-sided tests or its absolute $t$ values for two-sided tests. In each of 5,000 permutations, we randomly flipped the sign of each participant’s entire time course and recorded the highest cluster score[61]. We compared each observed score with these permutation maxima and calculated $p$ values using the plus-one correction. This accounted for testing across time separately for each model and contrast. For two-sided tests, positive and negative clusters were formed separately. Supplementary Table 2 reports cluster scores and corrected $p$ values. It also reports the average effect within each cluster (mean Fisher $z$ or mean paired difference), with a descriptive 95% confidence interval.

### *Sensitivity analyses*

We assessed joint-model correspondence in two separate sensitivity analyses using partial Spearman correlations. The first controlled for speaker and contextual-semantic distances. The second controlled for four acoustic measures: absolute differences in critical-word mean $F_0$ and voiced-frame $F_0$ standard deviation, Euclidean distance between log-transformed normalized spectral band powers, and $F_0$-contour distance aligned to each EEG window without a time shift. In each analysis, we regressed the ranked neural and joint-model distances on the ranked covariates and correlated the residuals. We used the same trial resampling, averaging and Fisher transformation as in the primary analysis, and the same two-sided cluster tests for joint-model correspondence and paired AI-human differences.

## Bayesian individual-difference models

We used Bayesian regression to estimate associations between questionnaire scores and RSA measures. Using data from the same 92 participants, we fitted two Gaussian regression models in brms[62]. The first model jointly analyzed AI correspondence with the speaker model (90-450 ms) and the joint speaker-semantic model (270-970 ms), allowing the residuals to correlate. The second model analyzed the human-minus-AI difference in joint-model correspondence (450-790 ms).

For each outcome, we averaged each participant’s Fisher $z$ values from the unadjusted RSA over the relevant time window. The two windows for the AI measures came from group-level positive clusters in the human condition, and the window for the joint-model difference came from the paired speaker source comparison.

The six predictors were the four GAToRS subscales, the AI trust/sincerity composite and the 18-item MAILS AI Literacy score. We standardized predictors and outcomes across participants before fitting the models. We used Normal(0, 0.50) priors for regression coefficients, Student-$t$(3, 0, 1) priors for intercepts, Exponential(1) priors for residual standard deviations and LKJ(2) priors for the residual correlation in the two-outcome AI model. For each model, we ran four chains with 4,000 iterations per chain, including 2,000 warmup iterations (*adapt_delta = 0.99 and maximum tree depth = 13*).

We report posterior means, 95% equal-tailed credible intervals and the probability of direction (*pd*), defined as the larger of the posterior probabilities that a coefficient is positive or negative[63]. Across both models, the maximum $\hat{R}$ was 1.0015 and the minimum bulk effective sample size was 3,385. There were no divergent transitions or maximum tree-depth hits.

## Author contributions

Xiaohui Rao: Conceptualization, Methodology, Formal analysis, Investigation, Visualization, Writing-Original Draft, Writing-Review & Editing. Hanlin Wu: Conceptualization, Methodology, Formal analysis, Investigation, Writing-Review & Editing. Max S. Dunn: Conceptualization, Methodology, Writing-Review & Editing. Clara D. Martin: Conceptualization, Methodology, Writing-Review & Editing. Benjamin R. Cowan: Conceptualization, Methodology, Writing-Review & Editing. Zhenguang G. Cai: Conceptualization, Writing-Review & Editing, Supervision, Funding acquisition.

## Funding

This work was funded by the General Research Fund (14601525), University Grants Committee, Hong Kong. Clara Martin was supported by an institutional grant from the Basque Government [BERC 2022-2025 program] awarded to the BCBL, and has also received funding from the European Union’s Horizon Europe research and innovation programme under the Marie Skłodowska-Curie grant agreement No 101226709-HUM.AI.N-ACCENT, and the Spanish State Research Agency [PID2023-148756NB-I00 to CDM].

## Ethics declarations

*Competing interests*

The authors declare no competing interests.

# Supplementary Fig. 1 | Scalp topographies of age-congruency effects over time

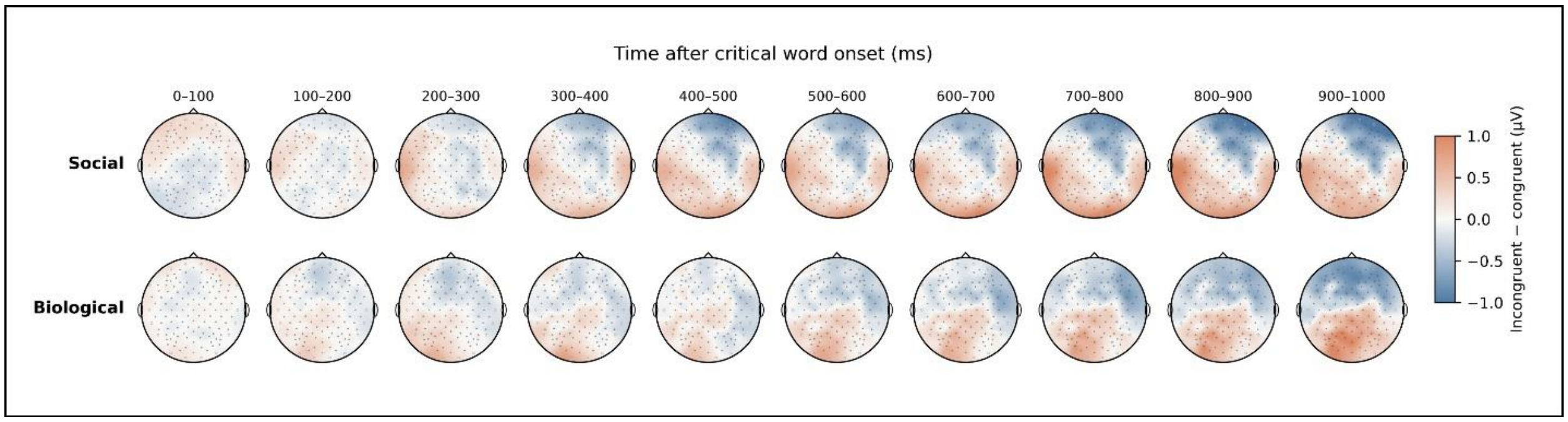

Scalp maps show mean incongruent-minus-congruent amplitudes for social (top row) and biological (bottom row) statements. Effects were averaged with equal weight across human and AI speech in 92 participants with usable recordings in both conditions. Each map shows a 100-ms interval between 0 and 1000 ms after critical-word onset. All maps use the same color scale (−1 to +1 μV).

# Supplementary Fig. 2 | Voice pretests

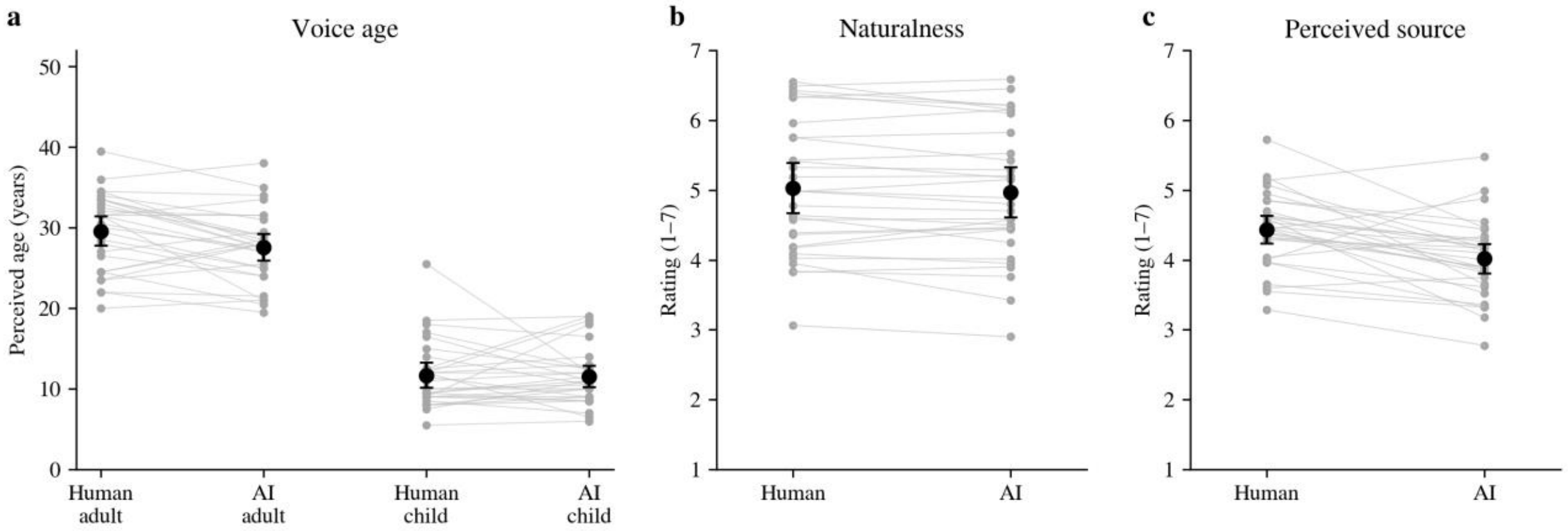

Reanalyzed raw ratings from 30 retained raters per task. ***a***, Perceived age for adult and child voices in each speaker source condition (two voices per cell). ***b***, Naturalness (1, completely unnatural; 7, completely natural). ***c***, Perceived speaker source (1, definitely AI-generated; 7, definitely human). Small connected points show paired rater means; large points and error bars show means and 95% confidence intervals across raters. Each naturalness/speaker source mean averages 80 recordings.

# Supplementary Table 1 | Complete ERP mixed-effects model estimates

A, 300-600 ms analyses. B, 600-1000 ms analyses. Each part reports the topographic models followed by the ROI models.

**A1. Conventional 300-600 ms: topographic models**

| *Fixed effects* | *β [95% CI]* | *SE* | *df* | *t* | *p* |
| --- | --- | --- | --- | --- | --- |
| **Posteriority** | | | | | |
| Intercept | 0.04 [-0.01, 0.10] | 0.03 | 55663.40 | 1.46 | 0.143 |
| Congruency | -0.0017 [-0.12, 0.11] | 0.06 | 55663.40 | -0.03 | 0.977 |
| Speaker Source | -0.01 [-0.13, 0.10] | 0.06 | 55663.40 | -0.25 | 0.806 |
| Domain | 0.02 [-0.09, 0.14] | 0.06 | 55663.40 | 0.39 | 0.696 |
| Posteriority | 0.74 [0.47, 1.02] | 0.14 | 80.81 | 5.39 | < 0.001 |
| Congruency× Speaker Source | -0.02 [-0.25, 0.21] | 0.12 | 55663.40 | -0.19 | 0.848 |
| Congruency× Domain | -0.01 [-0.24, 0.23] | 0.12 | 55663.40 | -0.05 | 0.963 |
| Speaker Source × Domain | 0.04 [-0.19, 0.27] | 0.12 | 55663.40 | 0.32 | 0.752 |
| Congruency× Posteriority | 0.12 [-0.35, 0.60] | 0.24 | 90.41 | 0.51 | 0.609 |
| Speaker Source × Posteriority | 0.04 [-0.74, 0.81] | 0.39 | 80.00 | 0.09 | 0.928 |
| Domain × Posteriority | -0.23 [-0.78, 0.32] | 0.27 | 79.96 | -0.84 | 0.404 |
| Congruency× Speaker Source × Domain | 0.02 [-0.44, 0.48] | 0.24 | 55663.40 | 0.09 | 0.930 |
| Congruency× Speaker Source × Posteriority | 0.42 [-0.05, 0.89] | 0.24 | 52390.24 | 1.77 | 0.077 |
| Congruency× Domain × Posteriority | 0.01 [-0.46, 0.47] | 0.24 | 55701.54 | 0.03 | 0.974 |
| Speaker Source × Domain × Posteriority | -0.14 [-0.61, 0.32] | 0.24 | 55705.30 | -0.60 | 0.546 |
| Congruency× Speaker Source × Domain × Posteriority | -0.76 [-1.68, 0.17] | 0.47 | 55743.30 | -1.60 | 0.110 |
| | | | | | |
| **Laterality** | | | | | |
| Intercept | 0.04 [-0.02, 0.10] | 0.03 | 55960.00 | 1.45 | 0.148 |
| Congruency | -0.0017 [-0.12, 0.12] | 0.06 | 55960.00 | -0.03 | 0.977 |
| Speaker Source | -0.01 [-0.13, 0.10] | 0.06 | 55960.00 | -0.24 | 0.809 |
| Domain | 0.02 [-0.09, 0.14] | 0.06 | 55960.00 | 0.39 | 0.700 |
| Laterality | 0.17 [0.05, 0.29] | 0.06 | 55960.00 | 2.81 | 0.005 |
| Congruency× Speaker Source | -0.02 [-0.26, 0.21] | 0.12 | 55960.00 | -0.19 | 0.849 |
| Congruency× Domain | -0.01 [-0.24, 0.23] | 0.12 | 55960.00 | -0.05 | 0.964 |
| Speaker Source × Domain | 0.04 [-0.20, 0.27] | 0.12 | 55960.00 | 0.31 | 0.755 |
| Congruency× Laterality | 0.18 [-0.05, 0.41] | 0.12 | 55960.00 | 1.50 | 0.133 |
| Speaker Source × Laterality | 0.03 [-0.21, 0.26] | 0.12 | 55960.00 | 0.22 | 0.829 |
| Domain × Laterality | -0.03 [-0.27, 0.20] | 0.12 | 55960.00 | -0.28 | 0.778 |
| Congruency× Speaker Source × Domain | 0.02 [-0.45, 0.49] | 0.24 | 55960.00 | 0.09 | 0.930 |
| Congruency× Speaker Source × Laterality | -0.19 [-0.66, 0.27] | 0.24 | 55960.00 | -0.81 | 0.416 |
| Congruency× Domain × Laterality | 0.14 [-0.33, 0.61] | 0.24 | 55960.00 | 0.58 | 0.561 |
| Speaker Source × Domain × Laterality | 0.14 [-0.33, 0.61] | 0.24 | 55960.00 | 0.57 | 0.566 |
| Congruency× Speaker Source × Domain × Laterality | 0.22 [-0.72, 1.16] | 0.48 | 55960.00 | 0.46 | 0.644 |

Note. Posteriority model: Amplitude ~ Congruency* Speaker Source * Domain * Posteriority + (1 + Congruency:Posteriority + Speaker Source:Posteriority || Participant) + (1 + Posteriority || Item). Laterality model: Amplitude ~ Congruency* Speaker Source * Domain * Laterality + (1 | Participant) + (1 | Item).

**A2. Conventional 300-600 ms: ROI models**

| *Fixed effects* | $\beta$ *[95% CI]* | *SE* | *df* | *t* | *p* |
| --- | --- | --- | --- | --- | --- |
| Intercept | -0.220 [-0.357, -0.084] | 0.069 | 146.90 | -3.19 | 0.002 |
| Congruency | 0.005 [-0.081, 0.092] | 0.044 | 13810.00 | 0.12 | 0.901 |
| Speaker Source | 0.078 [-0.014, 0.170] | 0.047 | 978.60 | 1.67 | 0.096 |
| Domain | -0.106 [-0.242, 0.031] | 0.069 | 78.05 | -1.54 | 0.128 |
| Congruency × Speaker Source | -0.085 [-0.260, 0.090] | 0.089 | 3989.00 | -0.95 | 0.341 |
| Congruency × Domain | -0.118 [-0.291, 0.055] | 0.088 | 13810.00 | -1.34 | 0.180 |
| Speaker Source × Domain | 0.047 [-0.126, 0.220] | 0.088 | 13810.00 | 0.54 | 0.593 |
| Congruency × Speaker Source × Domain | -0.098 [-0.444, 0.248] | 0.176 | 13840.00 | -0.56 | 0.578 |

Note. ROI model: Amplitude ~ Congruency * Speaker Source * Domain + (1 | TrialID) + (1 | Participant) + (1 | Item) + (1 + Speaker Source + Congruency:Speaker Source | Channel).

**B1. Conventional 600-1000 ms: topographic models**

| *Fixed effects* | *β [95% CI]* | *SE* | *df* | *t* | *p* |
| --- | --- | --- | --- | --- | --- |
| **Posteriority** | | | | | |
| Intercept | -0.03 [-0.10, 0.03] | 0.03 | 55590.82 | -0.99 | 0.322 |
| Congruency | -0.01 [-0.14, 0.13] | 0.07 | 55590.82 | -0.09 | 0.926 |
| Speaker Source | -0.0040 [-0.14, 0.13] | 0.07 | 55590.82 | -0.06 | 0.954 |
| Domain | 0.05 [-0.09, 0.19] | 0.07 | 55590.82 | 0.73 | 0.467 |
| Posteriority | 1.71 [1.18, 2.24] | 0.27 | 124.22 | 6.36 | < 0.001 |
| Congruency× Speaker Source | -0.04 [-0.32, 0.23] | 0.14 | 55590.82 | -0.32 | 0.749 |
| Congruency× Domain | 0.01 [-0.27, 0.28] | 0.14 | 55590.82 | 0.05 | 0.959 |
| Speaker Source × Domain | 0.09 [-0.18, 0.36] | 0.14 | 55590.82 | 0.65 | 0.517 |
| Congruency× Posteriority | 0.54 [0.26, 0.81] | 0.14 | 55714.19 | 3.85 | < 0.001 |
| Speaker Source × Posteriority | -0.07 [-0.47, 0.33] | 0.20 | 82.18 | -0.33 | 0.744 |
| Domain × Posteriority | -0.21 [-0.88, 0.46] | 0.34 | 117.17 | -0.61 | 0.541 |
| Congruency× Speaker Source × Domain | 0.05 [-0.50, 0.59] | 0.28 | 55590.82 | 0.18 | 0.861 |
| Congruency× Speaker Source × Posteriority | 0.15 [-0.40, 0.69] | 0.28 | 55710.74 | 0.53 | 0.600 |
| Congruency× Domain × Posteriority | -0.26 [-0.81, 0.29] | 0.28 | 55723.88 | -0.93 | 0.351 |
| Speaker Source × Domain × Posteriority | -0.47 [-1.27, 0.32] | 0.40 | 81.16 | -1.18 | 0.241 |
| Congruency× Speaker Source × Domain × Posteriority | -0.33 [-1.43, 0.76] | 0.56 | 55710.22 | -0.60 | 0.548 |
| | | | | | |
| **Laterality** | | | | | |
| Intercept | -0.03 [-0.10, 0.03] | 0.04 | 55960.00 | -0.98 | 0.329 |
| Congruency | -0.01 [-0.15, 0.13] | 0.07 | 55960.00 | -0.09 | 0.927 |
| Speaker Source | -0.0040 [-0.14, 0.13] | 0.07 | 55960.00 | -0.06 | 0.955 |
| Domain | 0.05 [-0.09, 0.19] | 0.07 | 55960.00 | 0.72 | 0.474 |
| Laterality | 0.29 [0.15, 0.42] | 0.07 | 55960.00 | 4.03 | < 0.001 |
| Congruency× Speaker Source | -0.04 [-0.32, 0.23] | 0.14 | 55960.00 | -0.32 | 0.753 |
| Congruency× Domain | 0.01 [-0.27, 0.28] | 0.14 | 55960.00 | 0.05 | 0.960 |
| Speaker Source × Domain | 0.09 [-0.19, 0.37] | 0.14 | 55960.00 | 0.64 | 0.524 |
| Congruency× Laterality | 0.24 [-0.04, 0.52] | 0.14 | 55960.00 | 1.69 | 0.091 |
| Speaker Source × Laterality | -0.03 [-0.31, 0.25] | 0.14 | 55960.00 | -0.23 | 0.821 |
| Domain × Laterality | 0.20 [-0.08, 0.48] | 0.14 | 55960.00 | 1.40 | 0.161 |
| Congruency× Speaker Source × Domain | 0.05 [-0.51, 0.60] | 0.28 | 55960.00 | 0.17 | 0.863 |
| Congruency× Speaker Source × Laterality | -0.12 [-0.67, 0.44] | 0.28 | 55960.00 | -0.42 | 0.675 |
| Congruency× Domain × Laterality | 0.09 [-0.46, 0.65] | 0.28 | 55960.00 | 0.32 | 0.745 |
| Speaker Source × Domain × Laterality | 0.22 [-0.33, 0.77] | 0.28 | 55960.00 | 0.78 | 0.438 |
| Congruency× Speaker Source × Domain × Laterality | -0.18 [-1.28, 0.93] | 0.57 | 55960.00 | -0.31 | 0.756 |

Note. Posteriority model: Amplitude ~ Congruency * Speaker Source * Domain * Posteriority + (1 + Posteriority + Posteriority:Domain || Participant) + (1 + Posteriority + Posteriority:Speaker Source + Posteriority:Domain || Item). Laterality model: Amplitude ~ Congruency * Speaker Source * Domain * Laterality + (1 | Participant) + (1 | Item)

### B2. Conventional 600-1000 ms: anterior ROI models

| *Fixed effects* | $\beta$ *[95% CI]* | *SE* | *df* | *t* | *p* |
| --- | ---: | ---: | ---: | ---: | ---: |
| Intercept | -0.644 [-0.911, -0.377] | 0.135 | 109.50 | -4.78 | < 0.001 |
| Congruency | -0.297 [-0.548, -0.046] | 0.128 | 13810.00 | -2.32 | 0.021 |
| Speaker Source | 0.095 [-0.159, 0.349] | 0.129 | 13860.00 | 0.73 | 0.463 |
| Domain | 0.030 [-0.284, 0.343] | 0.158 | 78.77 | 0.19 | 0.852 |
| Congruency × Speaker Source | -0.315 [-0.818, 0.188] | 0.257 | 13850.00 | -1.23 | 0.220 |
| Congruency × Domain | 0.033 [-0.470, 0.535] | 0.256 | 13810.00 | 0.13 | 0.898 |
| Speaker Source × Domain | 0.234 [-0.269, 0.737] | 0.256 | 13810.00 | 0.91 | 0.361 |
| Congruency × Speaker Source × Domain | 0.355 [-0.651, 1.361] | 0.513 | 13850.00 | 0.69 | 0.489 |

Note. Anterior ROI model: Amplitude ~ Congruency * Speaker Source * Domain + (1 | TrialID) + (1 | Participant) + (1 | Item) + (1 | Channel).

**B3. Conventional 600-1000 ms: posterior ROI models**

| *Fixed effects* | $\beta$ *[95% CI]* | *SE* | *df* | *t* | *p* |
| --- | ---: | ---: | ---: | ---: | ---: |
| Intercept | 0.778 [0.517, 1.040] | 0.132 | 106.80 | 5.89 | < 0.001 |
| Congruency | 0.304 [0.071, 0.538] | 0.119 | 13800.00 | 2.56 | 0.011 |
| Speaker Source | -0.011 [-0.246, 0.225] | 0.120 | 13860.00 | -0.09 | 0.929 |
| Domain | -0.196 [-0.513, 0.120] | 0.159 | 78.34 | -1.24 | 0.221 |
| Congruency × Speaker Source | -0.054 [-0.540, 0.431] | 0.247 | 472.40 | -0.22 | 0.826 |
| Congruency × Domain | -0.330 [-0.797, 0.136] | 0.238 | 13800.00 | -1.39 | 0.165 |
| Speaker Source × Domain | -0.233 [-0.699, 0.234] | 0.238 | 13810.00 | -0.98 | 0.328 |
| Congruency × Speaker Source × Domain | -0.066 [-0.999, 0.868] | 0.476 | 13840.00 | -0.14 | 0.890 |

Note. Posterior ROI model: Amplitude ~ Congruency * Speaker Source * Domain + (1 | TrialID) + (1 + Congruency:Speaker Source | Participant) + (1 | Item) + (1 + Congruency:Speaker Source | Channel).

## Supplementary Table 2 | RSA temporal clusters in primary and sensitivity analyses

| *Analysis / contrast* | *Span (ms)* | *Cluster mass* | $p$ | *Mean z [95% CI]* |
|---|---|---|---|---|
| Unadjusted: human speaker | 90-450 | 48.41 | 0.016 | 0.0031 [0.0011, 0.0052] |
| Unadjusted: human joint | 270-970 | 91.21 | 0.006 | 0.0060 [0.0016, 0.0103] |
| Unadjusted: AI-human joint | 450-790 | 40.82 | 0.034 | -0.0078 [-0.0144, -0.0012] |
| Component-adjusted: human joint | 70-650 | 75.67 | 0.012 | 0.0051 [0.0016, 0.0086] |
| Component-adjusted: human joint | 690-970 | 33.84 | 0.047 | 0.0048 [0.0007, 0.0090] |
| Component-adjusted: AI-human joint | 70-350 | 38.67 | 0.042 | -0.0074 [-0.0124, -0.0023] |
| Component-adjusted: AI-human joint | 410-670 | 36.29 | 0.045 | -0.0076 [-0.0132, -0.0020] |
| Acoustic-adjusted: human joint | 70-970 | 116.09 | 0.003 | 0.0058 [0.0018, 0.0099] |
| Acoustic-adjusted: AI-human joint | 450-670 | 28.44 | 0.049 | -0.0082 [-0.0148, -0.0015] |

Note. Speaker and contextual-semantic correspondence tests were one-sided for positive correspondence. Joint correspondence tests and paired contrasts were two-sided. The family-wise error rate was controlled across time within each model and contrast. Mean $z$ (95% CI) summarises participant-level Fisher z values averaged over each cluster window. For paired contrasts, values are AI minus human, with negative values indicating stronger correspondence for human speech. Component adjustment controls speaker and semantic distances; acoustic adjustment controls mean *F*0, *F*0 SD, spectral shape and *F*0 contour.

## Supplementary Table 3 | Complete Bayesian questionnaire coefficients

| *Outcome* | *Predictor* | $\beta$ | *95% CrI* | *pd (%)* |
| --- | --- | --- | --- | --- |
| AI speaker model | Personal-level positive attitudes | 0.053 | [-0.199, 0.305] | 66.16 |
| AI speaker model | Personal-level negative attitudes | 0.060 | [-0.171, 0.286] | 70.29 |
| AI speaker model | Societal-level positive attitudes | -0.058 | [-0.296, 0.183] | 68.65 |
| AI speaker model | Societal-level negative attitudes | 0.124 | [-0.101, 0.351] | 86.56 |
| AI speaker model | AI trust/sincerity | 0.027 | [-0.214, 0.273] | 58.30 |
| AI speaker model | AI literacy | -0.043 | [-0.258, 0.173] | 65.35 |
| AI joint model | Personal-level positive attitudes | -0.016 | [-0.260, 0.235] | 54.89 |
| AI joint model | Personal-level negative attitudes | -0.005 | [-0.225, 0.217] | 51.78 |
| AI joint model | Societal-level positive attitudes | 0.256 | [0.029, 0.487] | 98.56 |
| AI joint model | Societal-level negative attitudes | -0.149 | [-0.375, 0.069] | 91.16 |
| AI joint model | AI trust/sincerity | -0.076 | [-0.320, 0.169] | 73.95 |
| AI joint model | AI literacy | -0.060 | [-0.276, 0.151] | 71.01 |
| Human - AI joint model | Personal-level positive attitudes | 0.040 | [-0.201, 0.287] | 62.59 |
| Human - AI joint model | Personal-level negative attitudes | 0.004 | [-0.217, 0.225] | 51.68 |
| Human - AI joint model | Societal-level positive attitudes | -0.304 | [-0.531, -0.077] | 99.64 |
| Human - AI joint model | Societal-level negative attitudes | 0.125 | [-0.096, 0.338] | 87.02 |
| Human - AI joint model | AI trust/sincerity | 0.043 | [-0.198, 0.280] | 64.44 |
| Human - AI joint model | AI literacy | 0.100 | [-0.112, 0.312] | 82.64 |

Note. All six predictors were entered jointly ($n = 92$). $\beta$ is the standardized posterior mean, CrI is the 95% equal-tailed credible interval, and pd is the probability of direction. Speaker Source contrasts are human minus AI.